\documentclass[conference]{IEEEtran}

\IEEEoverridecommandlockouts

\usepackage{times}
\usepackage[numbers]{natbib}
\usepackage{multicol}
\usepackage{amsmath,amssymb}
\usepackage{graphicx}
\usepackage{booktabs}
\usepackage{multirow}
\usepackage{xcolor}
\usepackage{capt-of}
\usepackage[bookmarks=true]{hyperref}

\newcommand{\ours}{\textsc{AgenDexGrasp}}

\begin{document}

\title{\ours{}: Universal Cross-Embodiment Dexterous Grasping with Agent-Learned Skills}

\author{
\IEEEauthorblockN{
Xin Fei\textsuperscript{1,*},
Yuhong Chen\textsuperscript{2,*},
Siheng Wang\textsuperscript{3},
Jiawei Li\textsuperscript{3},
Yijie Liao\textsuperscript{1},
Jiajin Wu\textsuperscript{3}, \\
Zhuowei Liang\textsuperscript{3},
Rui Yang\textsuperscript{1,3},
Yijie Gu\textsuperscript{3},
Zhaoyu Mu\textsuperscript{4},
Zixuan Liu\textsuperscript{1},
Lin Shao\textsuperscript{1,3,$\dagger$}
}
\IEEEauthorblockA{
\textsuperscript{1}School of Computing, National University of Singapore \\
\textsuperscript{2}School of Electrical and Electronic Engineering, Nanyang Technological University \\
\textsuperscript{3}RoboScience \quad
\textsuperscript{4}University of California, San Diego
}
\IEEEauthorblockA{
\textsuperscript{*}Equal contribution \quad
\textsuperscript{$\dagger$}Corresponding author \\[3pt]
\href{https://nus-lins-lab.github.io/AgenDexGraspWeb/}{\textcolor[HTML]{1F7A66}{\texttt{nus-lins-lab.github.io/AgenDexGraspWeb}}}
}
}

\IEEEaftertitletext{%
    \noindent\begin{minipage}{\textwidth}
        \centering
        \includegraphics[width=\linewidth]{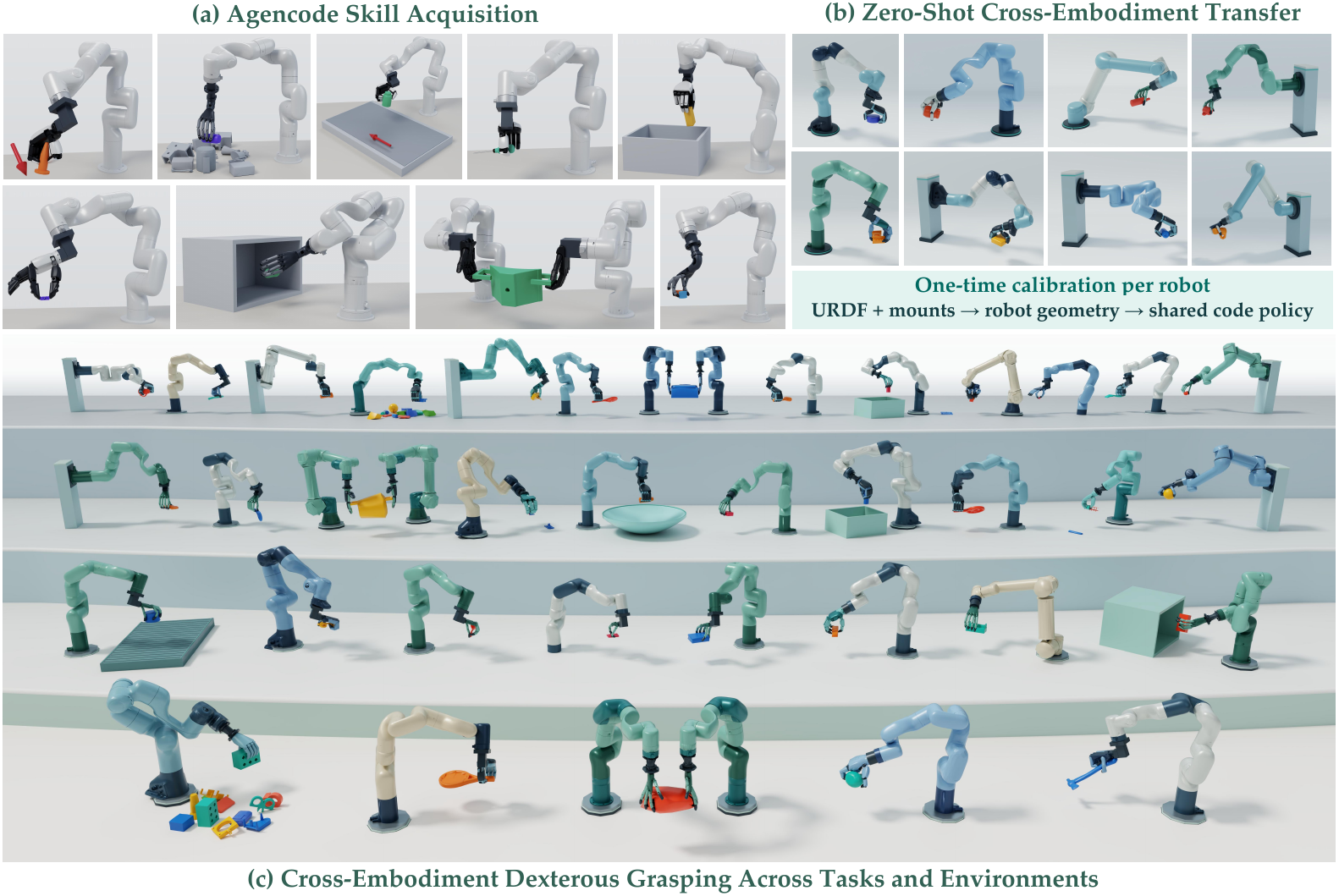}
        \captionof{figure}{\textbf{Overview of AgenDexGrasp.} (a) A coding agent autonomously develops a library of reusable grasping skills. (b) One-time geometric calibration enables shared code policies to transfer zero-shot across diverse hands, arms, and mounting configurations. (c) AgenDexGrasp generalizes across a wide range of dexterous grasping tasks, environments, and embodiments.}
        \label{fig:teaser}
    \end{minipage}\par
}

\maketitle

\begin{abstract}
Despite substantial progress in dexterous grasping, existing approaches remain largely task-specific, requiring extensive engineering across tasks, environments, and robot embodiments. We present AgenDexGrasp, a unified framework for general-purpose dexterous grasping that enables autonomous skill acquisition, reuse, and transfer. Built on a shared infrastructure for perception, control, simulation, and verification, AgenDexGrasp employs a coding agent to develop and refine a library of closed-loop code policies through iterative code generation and simulation feedback. The resulting library covers general, conditional, functional, dynamic, tiny and flat object, multi-object, and bimanual grasping, as well as grasping in dense clutter and confined spaces. Through geometry-conditioned code policies, AgenDexGrasp enables a single policy per task to generalize zero-shot to unseen hands, arms, and mounting configurations, with optional lightweight few-shot adaptation.
\end{abstract}

\IEEEpeerreviewmaketitle

\section{Introduction}
\label{sec:intro}


Dexterous grasping is a fundamental capability for robotic manipulation, including a wide spectrum of tasks that extend far beyond simply picking up an object. A general-purpose dexterous grasping system must accommodate diverse object geometries, satisfy directional and functional constraints, intercept moving objects, grasp tiny and flat objects, handle multiple objects simultaneously, extract target objects from dense clutter, and coordinate two hands to grasp objects beyond the capability of a single hand. These capabilities must further generalize across robot embodiments and workspace configurations, ranging from open tabletops to confined cabinets and boxes. Recent years have witnessed substantial progress in dexterous grasping, driven by large-scale synthetic datasets and learning-based policies trained in simulation~\citep{wang2023dexgraspnet,xu2023unidexgrasp,wan2023unidexgraspplusplus,wang2025unigrasptransformer,yuan2025demograsp,zhang2025robustdexgrasp}. Beyond general object grasping, specialized approaches have been developed for conditional and functional grasping~\citep{zhang2024graspxl,zhang2026congraspxl,wei2025afforddexgrasp,mao2026demofungrasp}, grasping in dense clutter~\citep{fei2026trograsppp,zhang2024dexgraspnet2,chen2025clutterdexgrasp}, multi-object grasping~\citep{li2024multigrasp,xiong2026modex}, bimanual grasping~\citep{yang2026ultradexgrasp,lin2026bidexgrasp}, grasping in confined workspaces~\citep{wang2026spacedex}, and cross-embodiment grasping~\citep{li2023gendexgrasp,wei2025dro,fei2025trograsp,yuan2025crossdex,wu2026dexgraspzero}.

\begin{table*}[t]
\centering
\caption{\textbf{Grasping tasks and success criteria.}}
\label{tab:tasks}
\footnotesize
\setlength{\tabcolsep}{6pt}
\renewcommand{\arraystretch}{1.15}
\begin{tabular}{@{}p{0.16\textwidth}p{0.25\textwidth}p{0.24\textwidth}p{0.27\textwidth}@{}}
\toprule
Task & Objects & Scene & Success criterion \\
\midrule
\multicolumn{4}{@{}l}{\textit{Tabletop grasping}} \\
General object grasping
  & One object, height $> 25$\,mm
  & Alone on the table
  & Lift $\ge 10$\,cm, hold $\ge 1$\,s \\
Conditional grasping
  & One object and an approach direction
  & Alone on the table
  & Lift $\ge 10$\,cm, hold $\ge 1$\,s; approach within $15^\circ$ of
    the given direction \\
Dynamic object grasping
  & One moving object, height $> 25$\,mm
  & On a moving conveyor belt or a rotating turntable
  & Lift $\ge 10$\,cm, hold $\ge 1$\,s \\
Tiny/flat object grasping
  & One object, height $\le 25$\,mm
  & Alone on the table
  & Lift $\ge 10$\,cm, hold $\ge 1$\,s \\
Functional grasping
  & One object, grasp and functional regions annotated by the agent
  & Alone on the table
  & Lift $\ge 10$\,cm, hold $\ge 1$\,s; hand on the grasp region,
    functional region unoccluded \\
Multi-object grasping
  & Two target objects
  & Side by side on the table
  & Lift $\ge 10$\,cm, hold $\ge 1$\,s; both objects in direct hand
    contact at once \\
Grasping in dense clutter
  & One visible target among 9--25 objects
  & Dropped at random into a dense pile on the table
  & Lift $\ge 10$\,cm, hold $\ge 1$\,s; no other object lifted with the
    target \\
Bimanual grasping
  & One large object, 22.5--27.5\,cm wide, with or without side handles
  & On the table, between two arm--hands
  & Lift $\ge 10$\,cm, hold $\ge 1$\,s; both hands in contact with the
    object throughout \\
\midrule
\multicolumn{4}{@{}l}{\textit{Confined-space grasping}} \\
In-cabinet grasping
  & One target, alone or among 4--5 objects
  & Inside an open-front cabinet
  & Lift $\ge 5$\,cm, fully outside for $\ge 1$\,s \\
In-box grasping
  & One target, alone or among 3--7 objects
  & Inside an open-top box
  & $\ge 2$\,cm above the box top for $\ge 1$\,s \\
\bottomrule
\end{tabular}
\end{table*}

Despite this progress, existing solutions remain largely fragmented across tasks, environments, and robot embodiments. Developing a new grasping capability typically requires substantial expert effort in designing task-specific objectives, constructing data pipelines, and training policies. Moreover, grasping behaviors encoded in neural network weights are often difficult to interpret, modify, and reuse across tasks and embodiments, making the development of a comprehensive dexterous grasping system increasingly costly. Recent advances in large language models (LLMs) have opened up new possibilities for automating the development of robotic skills. Beyond generating reward functions for reinforcement learning~\citep{ma2024eureka,xie2024text2reward,yu2023language}, LLMs can directly synthesize executable robot policies~\citep{liang2023code,huang2023voxposer,mu2024robocodex} and iteratively refine them based on execution feedback~\citep{chen2026controlled,kuroki2026closedloop,liu2026agencode}. Representing policies as code makes it possible to explicitly inspect and modify robotic behaviors, as well as reuse and compose existing skills to address new tasks. This motivates us to ask: \emph{Can a coding agent autonomously build a library of reusable and composable skills for general-purpose dexterous grasping across diverse tasks, environments, and robot embodiments?}

In this work, we present \textbf{AgenDexGrasp}, a unified framework for general-purpose dexterous grasping that integrates shared robotic infrastructure with a library of autonomously developed grasping skills. Each skill is represented as a closed-loop \emph{code policy} that directly maps point cloud observations and joint states to arm and hand joint targets. Given a task description and corresponding assets, a coding agent iteratively develops and refines code policies through rollout analysis, code modification, and simulation-based verification. The resulting skills are organized into a reusable and composable library covering diverse grasping tasks, including general-object, conditional, dynamic, functional, tiny-and-flat-object, multi-object, dense-clutter, and bimanual grasping across both open and confined environments. Furthermore, we enable cross-embodiment generalization by having the agent develop shared rules that derive grasp parameters from robot geometry, allowing a single code policy to transfer to unseen embodiments through one-time kinematic calibration. We evaluate AgenDexGrasp across 10 grasping tasks, achieving an average success rate of 87.1\% in simulation, while matching or outperforming specialized learning-based methods. For cross-embodiment grasping, a single code policy achieves an average zero-shot success rate of 84.2\% across 56 unseen robot configurations, improving to 91.7\% with at most 30 minutes of few-shot tuning per embodiment.

Our main contributions are summarized as follows:
\begin{itemize}
    \item We propose AgenDexGrasp, a unified framework for general-purpose dexterous grasping that enables a coding agent to autonomously develop reusable and composable code policies for diverse grasping tasks.
    \item We enable cross-embodiment dexterous grasping through geometry-conditioned code policies that support both zero-shot transfer and efficient few-shot adaptation to unseen hands, arms, and mounting configurations.
    \item AgenDexGrasp achieves an average success rate of 87.1\% in simulation across 10 grasping tasks, matching or outperforming state-of-the-art learning-based methods.
\end{itemize}
\section{Related Work}
\label{sec:related}

\subsection{Generalizable Dexterous Grasping}

Large-scale synthetic grasp datasets~\cite{wang2023dexgraspnet,zhang2024dexgraspnet2} and advances in simulation-based learning have substantially improved the generalization of dexterous grasping to unseen objects. Existing approaches leverage goal conditioning, geometry-aware curricula, policy distillation, and demonstration-based adaptation to learn grasping policies across diverse object geometries~\cite{xu2023unidexgrasp,wan2023unidexgraspplusplus,wang2025unigrasptransformer,yuan2025demograsp}. Incorporating visual feedback further enables closed-loop grasp execution and recovery from disturbances~\cite{singh2026dextrahrgb,zhang2025robustdexgrasp}. However, these approaches primarily focus on object-level generalization under relatively fixed task objectives and environmental conditions.

Beyond general object grasping, specialized methods have been developed to address diverse task requirements. Conditional and functional grasping impose constraints on approach directions and contact regions~\cite{zhang2024graspxl,zhang2026congraspxl,wei2025afforddexgrasp,mao2026demofungrasp}, while grasping in dense clutter and confined spaces requires reasoning about surrounding obstacles and spatial constraints~\cite{chen2025clutterdexgrasp,wang2026spacedex}. Multi-object and bimanual grasping further require coordinating contacts across multiple objects~\cite{li2024multigrasp,xiong2026modex} or between two hands~\cite{yang2026ultradexgrasp,lin2026bidexgrasp}. Despite substantial progress, these tasks are typically addressed through specialized algorithms, training pipelines, and task-specific engineering. In contrast, AgenDexGrasp employs a unified skill development framework in which a coding agent autonomously develops, refines, and reuses grasping skills across diverse tasks and environments.

\subsection{Agent-Driven Robot Policy Synthesis}

Recent advances in large language models (LLMs) have opened new avenues for automating robot policy development. Early efforts leverage LLMs to generate reward functions for reinforcement learning~\cite{xie2024text2reward,ma2024eureka}, while subsequent approaches directly represent robot policies as executable programs that translate sensory observations and task specifications into robot actions~\cite{liang2023code,huang2023voxposer,mu2024robocodex}. More recent work incorporates execution feedback into iterative code generation, enabling agents to diagnose failures, refine policies, and reuse previously acquired skills~\cite{chen2026controlled,kuroki2026closedloop}. These approaches provide an explicit and editable representation of robotic behaviors, facilitating autonomous skill development and composition.

In dexterous manipulation, AGenCode~\cite{liu2026agencode} demonstrates that iterative code synthesis can produce closed-loop grasping policies that generalize to unseen objects, while DexRUA-Zero~\cite{liao2026dexruazero} explores the composition of previously acquired contact skills to solve novel tasks. Building on these advances, we investigate whether a single coding agent can systematically develop a reusable skill library that covers a broad spectrum of dexterous grasping tasks and generalizes across robot embodiments. To support reliable skill development at scale, AgenDexGrasp integrates iterative code refinement with paired simulation and regression testing, allowing the agent to improve policies while preserving previously acquired capabilities across objects and embodiments.

\begin{figure*}[t]
    \centering
    \includegraphics[width=\linewidth]{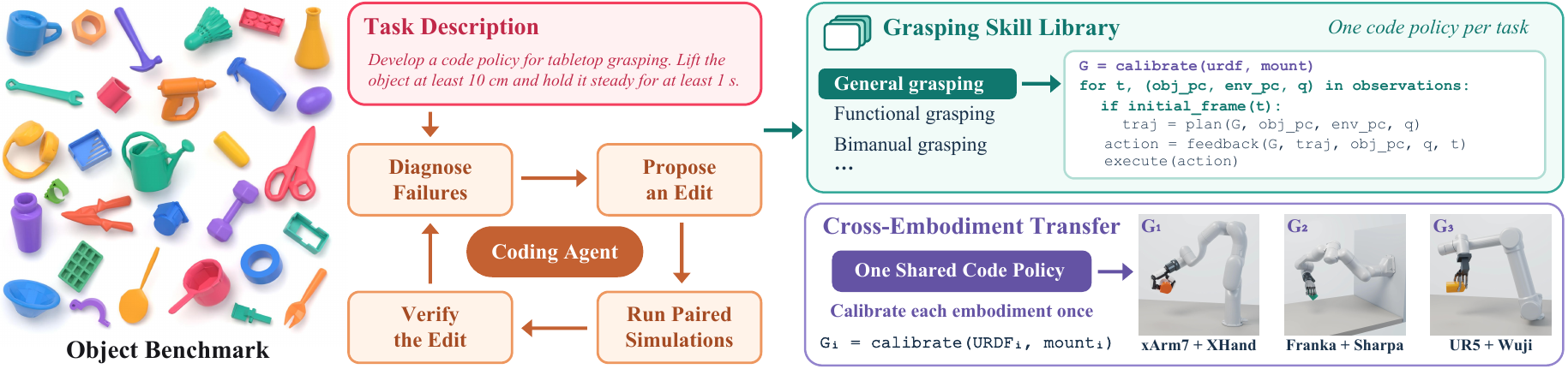}
    \caption{\small \textbf{Overview of AgenDexGrasp.} Given a task description and object assets, a coding agent autonomously develops closed-loop code policies through iterative failure diagnosis, code editing, simulation, and verification. The resulting policies form a reusable grasping skill library and generalize across robot embodiments through geometry-conditioned grasping rules and one-time kinematic calibration.}
    \label{fig:pipeline}
\end{figure*}

\subsection{Cross-Embodiment Dexterous Grasping}

Cross-embodiment dexterous grasping aims to transfer grasping capabilities across robots with diverse morphologies and kinematic structures. Existing grasp synthesis methods leverage shared geometric representations to model hand--object contacts and spatial relationships across heterogeneous dexterous hands~\cite{li2023gendexgrasp,wei2025dro,fei2025trograsp,fei2026trograsppp}. Extending such generalization to closed-loop grasp execution introduces additional challenges arising from differences in action spaces, kinematics, and contact dynamics. AnyDexGrasp~\cite{fang2025anydexgrasp} learns hand-specific decision models from grasp trials, while other approaches enable policy sharing through action space alignment, morphology encoding, or motion history~\cite{yuan2025crossdex,wu2026dexgraspzero,zhang2026dexformer,liu2026gott}. DexFormer~2.0~\cite{xu2026dexformer2} further extends policy sharing to diverse robotic arms and hands, demonstrating generalization to unseen arm--hand combinations.

For agent-generated code policies, a key challenge is transferring acquired skills to unseen embodiments without additional interaction or policy refinement. GrimoDex~\cite{huang2026grimodex} combines robot geometry with grasp trials on standardized objects to guide exploration on new robot configurations. In contrast, AgenDexGrasp enables zero-shot cross-embodiment transfer through geometry-conditioned code policies jointly developed across diverse embodiments. A one-time kinematic calibration extracts geometric quantities from the robot's URDF and mounting transforms, which shared grasping rules use to determine embodiment-specific grasp parameters. This enables a single closed-loop code policy per task to generalize to unseen hands, arms, and mounting configurations without additional rollouts, parameter tuning, or code modifications, while supporting optional few-shot adaptation.
\section{Method}
\label{sec:method}

\subsection{Problem Formulation}
\label{sec:formulation}

\paragraph{Grasping tasks}
A dexterous grasping task $\tau$ specifies the objects to grasp, the scene
around them, and a success criterion. We consider the ten tasks in
Table~\ref{tab:tasks}: eight \emph{tabletop} tasks and two
\emph{confined-space} tasks, in which the walls of a cabinet or a box
restrict the arm and the hand. Prior work addresses these tasks with
separate methods; we treat them as instances of one problem that differ
only in objects, scene, and success criterion. Each task is solved by one
skill, and all skills are kept in a skill library.

\paragraph{Cross-embodiment code policies}
We represent a grasping skill as a \emph{code policy} $\pi$: an executable
program that runs in closed loop with no neural network inside. At every
control step $t$, it maps an observation $o_t$ (the point clouds of the
target object and the scene, and the joint positions of the robot) to an
action $a_t = \pi(o_t)$, the joint position targets of the arm and the
hand. Being a program, the policy can be read, edited, and reused, which allows a
coding agent to develop it. The code policy $\pi$ can also be shared across
embodiments. An embodiment $e$ is defined by four components: the hand, the arm, how the
arm is mounted in the scene, and how the hand is mounted on the arm.
Instead of assuming a fixed robot, the policy reads the URDF and mounting
transforms of the embodiment it runs on, so a single program is shared
across hands, arms, and mounts. On an unseen hand, it runs zero-shot, with
no change to the code, or is further improved by few-shot tuning, as
detailed in Section~\ref{sec:xemb}.

\paragraph{Objective}
For each task, the objects are split into a training set
$\mathcal{D}_{\text{train}}$ and a held-out test set
$\mathcal{D}_{\text{test}}$, and the skill is developed on a set of
training embodiments $\mathcal{E}$. Let
$S(\pi;\, \mathcal{D}) \in [0, 1]$ denote the success rate of $\pi$ on the
task over the objects in $\mathcal{D}$, averaged over the embodiments in
$\mathcal{E}$. Given a task description and the robot and object assets, we seek a policy
that succeeds on unseen objects, while using only rollouts on
$\mathcal{D}_{\text{train}}$ during development:
\begin{equation}
  \pi^{*} = \arg\max_{\pi}\; S(\pi;\, \mathcal{D}_{\text{test}}).
  \label{eq:objective}
\end{equation}

\subsection{Agentic Skill Development}
\label{sec:agentic}

We solve Eq.~\eqref{eq:objective} by letting a coding agent improve
the policy one edit at a time. The agent never trains a network: its only
output is an edit to the program, and an edit is kept only if the robot
performs better in simulation. Starting from an initial policy $\pi_0$,
each iteration $k$ has four steps.

\begin{enumerate}
  \item \textbf{Diagnose.} The agent inspects the rollouts of the current
  policy $\pi_k$ on training objects to find how often it succeeds, which
  kinds of objects fail, and in which phase they fail: reaching, closing,
  or lifting.
  \item \textbf{Propose.} From this diagnosis, the agent writes a candidate
  policy $\pi'$ by editing the code: adjusting a parameter, rewriting a
  rule, or adding a behavior such as recovery from a slip.
  \item \textbf{Simulate.} The policies $\pi_k$ and $\pi'$ are run in
  parallel simulation on two sets of training objects, with the same
  initial states for both policies. The first is a batch $\mathcal{B}_k$
  sampled at random in every iteration, which measures whether the edit
  helps. The second is a fixed regression set $\mathcal{R}$, the same in
  every iteration, which checks that the edit does not break objects that
  already worked.
  \item \textbf{Verify.} Let
  $\Delta(\mathcal{D}) = S(\pi'; \mathcal{D}) - S(\pi_k; \mathcal{D})$ be
  the change in success rate on a set $\mathcal{D}$. The candidate replaces
  the current policy only if it improves on the random batch and does not
  get worse on the regression set:
  \begin{equation}
    \pi_{k+1} =
    \begin{cases}
      \pi' & \text{if } \Delta(\mathcal{B}_k) > 0
             \text{ and } \Delta(\mathcal{R}) \ge 0,\\
      \pi_k & \text{otherwise.}
    \end{cases}
    \label{eq:accept}
  \end{equation}
\end{enumerate}

Every edit and its outcome, accepted or rejected, is recorded and shown to
the agent in later iterations, so it does not repeat edits that have
already failed. Two choices keep the loop from overfitting. First,
$\mathcal{B}_k$ is redrawn from the training set at every iteration, so an
edit cannot be kept merely because it suits one fixed batch. Second, the
regression set prevents an edit from fixing some objects by breaking
others. The test set is never simulated during development, and its results
are never shown to the agent. When the iterations end, the policy is
frozen, stored in the skill library, and evaluated once on
$\mathcal{D}_{\text{test}}$.

\subsection{Cross-Embodiment Skill Acquisition}
\label{sec:xemb}

Existing code policies are embodiment-specific: the program contains
constants tuned for one robot, and a new robot requires retraining. Our
code policy replaces these constants with \emph{learned rules}: functions
that compute each grasp parameter, such as the opening width, the approach
angle, and the palm placement, from the geometry of the embodiment. This
geometry is described by a few quantities, such as how far the hand opens
under a shared closing motion and which palm poses the arm can reach from
its mount, all computed from the URDF alone by kinematics. One program
therefore serves all embodiments without being told which robot it
controls. Deploying on an unseen hand, arm, or mount requires only its
URDF: we compute the same quantities and apply the same rules, with no
rollout and no tuning, as shown in Figure~\ref{fig:xemb_code}.

\begin{figure}[t]
\footnotesize
\begin{verbatim}
# Embodiment-specific calibration (once)
def calibrate(urdf, mount):
    G = parse_kinematics(urdf, mount)

    # Hand morphology and articulation
    G.palm   = infer_palm_frame(G)
    G.digits = extract_finger_chains(G)
    G.thumb  = identify_opposing_digit(G)
    G.flex   = identify_flexion_axes(G)
    G.limits = extract_joint_limits(G)
    G.scale  = estimate_finger_reach(G)

    # Contact geometry and closing kinematics
    G.pads   = extract_finger_pads(G)
    G.poses  = generate_preshapes(G)
    G.paths  = simulate_closure_FK(G)
    G.gap    = mid_closure_aperture(G.paths)
    G.draw   = thumb_retraction(G)

    # Arm and mounting configuration
    G.base   = arm_base_transform(G)
    G.tool   = wrist_to_palm_transform(G)
    G.FK, G.IK = build_arm_solvers(G)
    return G

# Shared learned rules (frozen)
def plan(G, obj_pc, env_pc, q):
    shape = object_geometry(obj_pc)
    plane = support_plane(env_pc)

    # Preshape, curl, thumb opposition,
    # closure timing and grasp strength
    fingers = finger_rules(G, shape)

    # Palm placement and approach direction
    poses = pose_rules(G, shape, plane)
    grasps = feasible_grasps(G, poses, q)
    return rank_and_plan(grasps, fingers,
                         G, obj_pc, plane)

# Zero-shot execution on a new embodiment
G = calibrate(new_urdf, mount)
for t, (obj_pc, env_pc, q) in observations:
    if initial_frame(t):
        traj = plan(G, obj_pc, env_pc, q)
    action = feedback(G, traj, obj_pc, q, t)
    execute(action)
\end{verbatim}
\caption{\textbf{Cross-embodiment generalization of our shared code
policy.} A one-time calibration computes the geometric quantities of an
embodiment from its URDF and mount. Shared learned rules map these
quantities and the observation to arm and finger motions, refined by
closed-loop feedback. Zero-shot transfer reruns only the calibration; the
rules stay frozen.}
\label{fig:xemb_code}
\end{figure}

\paragraph{Shared learned rules}
The policy is a single program with a set of rule parameters, co-trained on
all training embodiments and then frozen. Its rules compute the grasp
parameters from the geometric quantities of the embodiment and the point
cloud of the object. During co-training, the agent keeps an edit to the
program only if the total success rises and no embodiment gets worse.
Because the program is never told which robot it controls, the agent cannot
fix a failing embodiment with a special case; it must write a rule on a
geometric quantity that separates this embodiment from the others. For example, the rule that widens the preshape of the Wuji Hand is written
on the ratio of thumb retraction to mid-closure aperture
(Figure~\ref{fig:xemb_code}), so an unseen hand with a similar ratio, such
as XHand Pro, receives the same wider preshape.

\begin{figure*}[t]
\centering
\includegraphics[width=\textwidth]{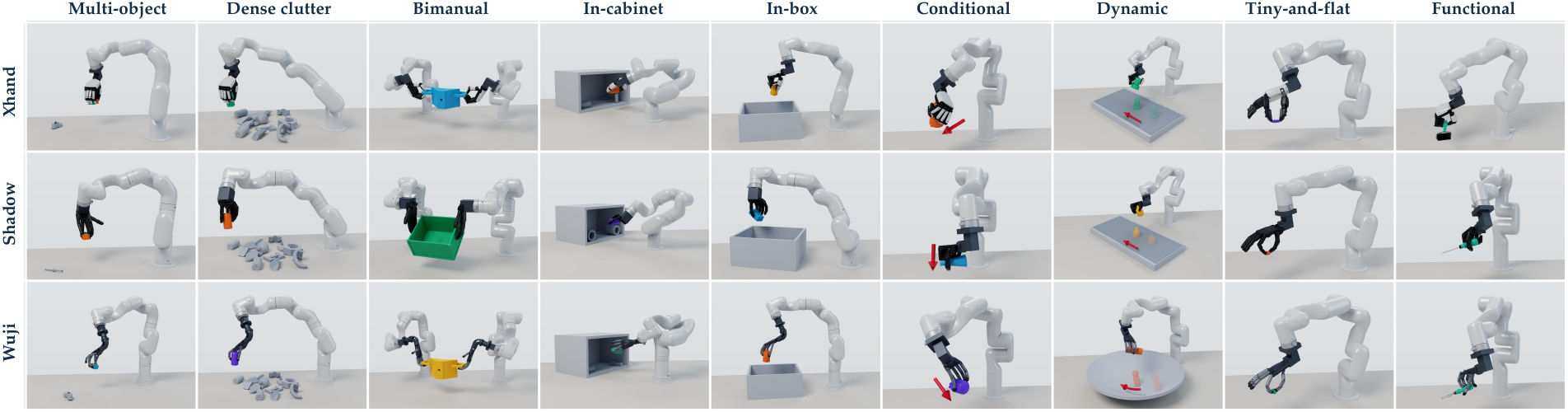}
\vspace{-20pt}
\caption{\textbf{Visualization in simulation across diverse dexterous grasping tasks.}}
\label{fig:multi_task}
\end{figure*}

\paragraph{Embodiment-specific geometric quantities}
Everything the rules know about an embodiment is computed once from its
URDF and mounting transforms by a calibration step, in the same way for
training and unseen embodiments, as shown in Figure~\ref{fig:xemb_code}.
The calibration answers three questions. First, what the hand looks like:
it finds the palm, the fingers, and the thumb in the kinematic tree and
measures the size of the hand. Second, how the hand closes: it simulates
the closing motion in forward kinematics, with no physics and no object,
and measures how wide the hand opens and how far the thumb retracts toward
the palm. These two quantities are the mid-closure aperture and the thumb
retraction used by the rule above. Third, where the arm can place the hand:
it builds kinematics solvers from the arm chain and the mount, which give
the reachable palm poses. Deploying on an unseen embodiment therefore
requires only rerunning the calibration, with no code edits, parameter
tuning, or rollouts. Transfer is most reliable when the new quantities fall
within the range seen in training, so training on more diverse embodiments
helps. Given a few trials on the new robot, the agent can also tune a few
rule parameters; we report this setting as few-shot.
\section{Experiments}
\label{sec:exp}

We conduct extensive experiments to evaluate AgenDexGrasp across diverse grasping tasks, scenes, and robot embodiments. Specifically, we aim to answer the following four research questions:

\begin{itemize}
    \item[{\hyperref[sec:coverage]{\textbf{Q1}}}] \textbf{Task Coverage and Performance.} Can AgenDexGrasp develop effective grasping skills across diverse grasping tasks and scenes?
    \item[{\hyperref[sec:xemb_exp]{\textbf{Q2}}}] \textbf{Cross-Embodiment Transfer.} Can a single grasping skill be shared across diverse arms, mounting configurations, and dexterous hands, and transferred to unseen hands in a zero-shot manner or with few-shot tuning?
    \item[{\hyperref[sec:comparison]{\textbf{Q3}}}] \textbf{Comparison with Learning-Based Methods.} How does AgenDexGrasp perform compared with state-of-the-art learning-based methods across different grasping tasks?
    \item[{\hyperref[sec:real]{\textbf{Q4}}}] \textbf{Real-World Deployment.} How effectively can the developed grasping skills be deployed in the real world?
\end{itemize}

\subsection{Experimental Setup}

\paragraph{Objects}
We use two large-scale object datasets: a \emph{general} set of objects
with diverse geometries and sizes, and a \emph{functional} set of objects
with functional semantics, which we build for functional grasping.

The general set builds upon the object library of
$\mathcal{T(R,O)}$~Grasp++~\citep{fei2026trograsppp}, which aggregates
object assets from Objaverse-XL~\citep{deitke2023objaversexl} and
UniDexGrasp~\citep{xu2023unidexgrasp}. After rescaling and affine
augmentation, it contains 99,098 physically validated object instances. We
split it into 89,278 instances for code iteration and 9,820 held-out
instances for evaluating generalization to unseen objects.

The functional set is needed because the general set lacks functional
semantics. We build it with a three-stage generative pipeline. First, a
language model (Gemini~2.5~Flash) expands each of 1,065 object categories,
such as power drills, cameras, and abacuses, into 50 structurally distinct
subtypes that are non-transparent and can be held in one hand, and writes
four appearance descriptions for each subtype. Second, a text-to-image
model (Gemini~3~Pro~Image) renders each description as a studio photograph
of a single object. Third, TRELLIS.2~\citep{xiang2025trellis2} converts
each image into a textured mesh. The functional set contains 236,109
objects from 52,874 subtypes. We split it by subtype within each category,
so that all variants of a subtype fall in the same split. We allocate 212,468 objects to code iteration and hold out the remaining 23,641 objects to evaluate generalization to unseen subtypes within seen categories.

Each task draws its objects from one of the two sets and keeps only the
objects that meet its requirements, such as a height limit for tiny and
flat objects. Training objects always come from the training split of the
source set and test objects from its test split, so test objects remain
unseen in every task. Table~\ref{tab:task_objects} lists the source, the
object constraint, and the object counts for each task.

\begin{table}[t]
\centering
\caption{\textbf{Objects used in each grasping task.}}
\label{tab:task_objects}
\footnotesize
\setlength{\tabcolsep}{4pt}
\resizebox{\columnwidth}{!}{%
\begin{tabular}{@{}llp{3.4cm}rr@{}}
\toprule
Task & Source & Object constraint & Train & Test \\
\midrule
General object grasping   & General    & height $> 25$\,mm   & 5,685 & 6,376 \\
Conditional grasping      & General    & height $> 25$\,mm   & 5,685 & 6,376 \\
Dynamic object grasping      & General    & height $> 25$\,mm   & 5,685 & 6,376 \\
Tiny/flat object grasping & General    & Settled height $\le 25$\,mm & 1,000 & 1,000 \\
Functional grasping       & Functional & Grasp and functional regions annotated by agent & 7,692 & 1,818 \\
Multi-object grasping     & General    & Two target objects & 1,000 & 1,000 \\
Grasping in dense clutter & General & Visible, 9--25 objects  & 1,000 & 1,000 \\
Bimanual grasping         & General & Width 22.5--27.5\,cm    & 1,000 & 1,000 \\
In-cabinet grasping       & General & Alone or among 4--5 objects    & 1,000 & 1,000 \\
In-box grasping   & General & Alone or among 3--7 objects      & 1,000 & 1,000 \\
\bottomrule
\end{tabular}%
}
\end{table}

\paragraph{Coding agent}
All code policies are developed with GPT-6.3~Astra at high reasoning effort. The same agent and infrastructure are used for every
task and every embodiment; only the task description and the assets differ.

\paragraph{Evaluation Setup.}
Existing dexterous grasping methods differ in simulator, object dataset,
and embodiment, and no benchmark covers all grasping tasks. We therefore
use two complementary protocols.

The first is our unified benchmark, built on NVIDIA Isaac
Sim~\citep{mittal2025isaaclab}, with simulation and control at 120~Hz and
the success criteria of Table~\ref{tab:tasks}. It has two settings. In the \textit{single-embodiment} setting, a separate
code policy is developed for each task and each embodiment. In the
\textit{cross-embodiment} setting, a single shared code policy is developed
jointly on multiple hands, arms, and mounts, and then evaluated on unseen
embodiments in two ways: \textit{zero-shot}, with no change to code or
parameters, and \textit{few-shot}, after the agent tunes the policy for at
most 30 minutes on each unseen embodiment.

The second protocol enables fair comparison with learning-based methods.
For each task, we develop and evaluate our code policy under the setup of
the corresponding baseline, including its simulator, embodiment, objects,
and success criterion, as summarized in Table~\ref{tab:baseline_settings}.

\subsection{Task Coverage and Performance}
\label{sec:coverage}

Table~\ref{tab:main} reports the grasping success rates of AgenDexGrasp across ten tasks in the single-embodiment setting. Using the same coding agent and shared infrastructure, we independently develop grasping policies for XHand, Shadow Hand, and Wuji Hand. Averaged across all tasks and hands, AgenDexGrasp achieves a success rate of 87.14\% on unseen objects, with a small gap between training and test performance. As illustrated in Figure~\ref{fig:multi_task}, the resulting skill library supports a diverse range of grasping behaviors, from single-object tabletop grasping to coordinated bimanual manipulation and object extraction in confined spaces. These results demonstrate that a unified agentic skill development process can consistently produce effective closed-loop grasping policies across diverse tasks, environments, and robotic hands.


\begin{table}[t]
\centering
\caption{\textbf{Single-embodiment grasping performance.}}
\label{tab:main}
\footnotesize
\setlength{\tabcolsep}{6pt}
\renewcommand{\arraystretch}{1.0}
\resizebox{\columnwidth}{!}{
\begin{tabular}{@{}p{3cm}cccccc@{}}
\toprule
& \multicolumn{2}{c}{XHand}
& \multicolumn{2}{c}{Shadow}
& \multicolumn{2}{c}{Wuji} \\
\cmidrule(lr){2-3}
\cmidrule(lr){4-5}
\cmidrule(lr){6-7}
Task
& Train & Test
& Train & Test
& Train & Test \\
\midrule
\multicolumn{7}{@{}l}{\textit{Tabletop Grasping}} \\
General object grasping & 96.48 & 96.17 & 93.25 & 93.52 & 92.42 & 92.58 \\
Conditional grasping & 93.53 & 93.79 & 86.74 & 86.20 & 88.39 & 88.11 \\
Dynamic object grasping & 93.54 & 93.17 & 89.65 & 89.73 & 89.28 & 89.58 \\
Tiny/flat object grasping & 88.70 & 87.40 & 92.20 & 89.20 & 93.10 & 94.50 \\
Functional grasping   & 89.29 & 91.25 & 85.66 & 86.30  & 90.15 & 91.20 \\
Multi-object grasping & 97.20 & 93.40 & 97.30 & 95.20 & 97.10 & 95.50 \\
Grasping in dense clutter & 92.40 & 88.50 & 88.70 & 85.00 & 92.60 & 91.00 \\
Bimanual grasping     & 81.50 & 77.50 & 85.10 & 80.10 & 83.40 & 79.20 \\
\midrule
\multicolumn{7}{@{}l}{\textit{Confined-Space Grasping}} \\
In-cabinet grasping   & 84.40 & 71.00 & 85.00 & 77.20 & 87.30 & 58.00 \\
In-box grasping       & 85.50 & 85.60 & 90.20 & 87.60 & 87.80 & 86.60 \\
\midrule
\textbf{Average}      & \textbf{90.25} & \textbf{87.78} & \textbf{89.38} & \textbf{87.01} & \textbf{90.15} & \textbf{86.63} \\
\bottomrule
\end{tabular}
}
\end{table}


\begin{table*}[t]
\centering
\caption{\textbf{Cross-embodiment performance on general object grasping.}}
\label{tab:xemb}
\footnotesize
\setlength{\tabcolsep}{7pt}            
\renewcommand{\arraystretch}{1.0}      
\resizebox{\textwidth}{!}{%
\begin{tabular}{@{}lll*{14}{c}@{}}
\toprule

\multicolumn{3}{@{}l}{\textbf{(a) Training arms}}
& \multicolumn{8}{c}{Seen Hands}
& \multicolumn{6}{c@{}}{Unseen Hands (Test)} \\
\cmidrule(r){1-3}
\cmidrule(lr){4-11}
\cmidrule(l){12-17}
& &
& \multicolumn{2}{c}{XHand}
& \multicolumn{2}{c}{Shadow}
& \multicolumn{2}{c}{Wuji}
& \multicolumn{2}{c}{\textbf{Avg.}}
& \multicolumn{2}{c}{XHand Pro}
& \multicolumn{2}{c}{Sharpa}
& \multicolumn{2}{c}{\textbf{Avg.}} \\
\cmidrule(lr){4-5}
\cmidrule(lr){6-7}
\cmidrule(lr){8-9}
\cmidrule(lr){10-11}
\cmidrule(lr){12-13}
\cmidrule(lr){14-15}
\cmidrule(l){16-17}
Arm & Arm Mount & Hand Mount
& Train & Test
& Train & Test
& Train & Test
& Train & Test
& Zero & Few
& Zero & Few
& Zero & Few \\
\midrule
\multirow{4}{*}{xArm7}
 & \multirow{2}{*}{Table} & Parallel
 & 95.53 & 95.33 & 92.61 & 92.85 & 91.75 & 91.95 & 93.30 & 93.38
 & 87.42 & 91.25 & 72.55 & 94.92 & 79.99 & 93.08 \\
 & & Vertical
 & 96.48 & 96.17 & 93.25 & 93.52 & 92.42 & 92.58 & 94.05 & 94.09
 & 88.14 & 91.45 & 73.42 & 93.27 & 80.78 & 92.36 \\
 & \multirow{2}{*}{Wall} & Parallel
 & 95.55 & 95.28 & 93.28 & 93.24 & 90.80 & 90.97 & 93.21 & 93.16
 & 85.51 & 90.39 & 72.32 & 94.60 & 78.91 & 92.50 \\
 & & Vertical
 & 96.46 & 96.20 & 93.91 & 93.80 & 91.75 & 91.52 & 94.04 & 93.84
 & 86.25 & 91.41 & 73.57 & 95.26 & 79.91 & 93.33 \\
\midrule
\multirow{4}{*}{Franka}
 & \multirow{2}{*}{Table} & Parallel
 & 91.52 & 90.59 & 87.85 & 87.56 & 85.54 & 85.46 & 88.30 & 87.87
 & 80.24 & 87.47 & 70.14 & 88.30 & 75.19 & 87.88 \\
 & & Vertical
 & 96.57 & 96.14 & 93.26 & 93.16 & 92.21 & 92.39 & 94.01 & 93.90
 & 87.88 & 91.41 & 73.16 & 95.39 & 80.52 & 93.40 \\
 & \multirow{2}{*}{Wall} & Parallel
 & 95.60 & 95.39 & 93.97 & 93.43 & 90.77 & 91.04 & 93.44 & 93.29
 & 84.07 & 90.51 & 73.54 & 92.55 & 78.80 & 91.53 \\
 & & Vertical
 & 96.24 & 95.48 & 93.86 & 93.80 & 91.05 & 91.56 & 93.71 & 93.62
 & 84.85 & 90.73 & 73.35 & 95.04 & 79.10 & 92.89 \\
\midrule
\multicolumn{3}{@{}l}{\textbf{Average}}
 & \textbf{95.49} & \textbf{95.07}
 & \textbf{92.75} & \textbf{92.67}
 & \textbf{90.78} & \textbf{90.93}
 & \textbf{93.01} & \textbf{92.89}
 & \textbf{85.54} & \textbf{90.58}
 & \textbf{72.76} & \textbf{93.67}
 & \textbf{79.15} & \textbf{92.12} \\
\midrule[0.9pt]
\addlinespace[2pt]

\multicolumn{3}{@{}l}{\textbf{(b) Unseen arms}}
& \multicolumn{8}{c}{Seen Hands}
& \multicolumn{6}{c@{}}{Unseen Hands (Test)} \\
\cmidrule(r){1-3}
\cmidrule(lr){4-11}
\cmidrule(l){12-17}
& &
& \multicolumn{2}{c}{XHand}
& \multicolumn{2}{c}{Shadow}
& \multicolumn{2}{c}{Wuji}
& \multicolumn{2}{c}{\textbf{Avg.}}
& \multicolumn{2}{c}{XHand Pro}
& \multicolumn{2}{c}{Sharpa}
& \multicolumn{2}{c}{\textbf{Avg.}} \\
\cmidrule(lr){4-5}
\cmidrule(lr){6-7}
\cmidrule(lr){8-9}
\cmidrule(lr){10-11}
\cmidrule(lr){12-13}
\cmidrule(lr){14-15}
\cmidrule(l){16-17}
Arm & Arm Mount & Hand Mount
& Zero & Few
& Zero & Few
& Zero & Few
& Zero & Few
& Zero & Few
& Zero & Few
& Zero & Few \\
\midrule
\multirow{4}{*}{xArm6}
 & \multirow{2}{*}{Table} & Parallel
 & 95.04 & 95.04 & 92.42 & 93.80 & 91.20 & 89.84 & 92.89 & 92.90
 & 86.72 & 91.25 & 72.19 & 94.57 & 79.45 & 92.91 \\
 & & Vertical
 & 96.08 & 96.41 & 93.63 & 94.26 & 92.03 & 92.03 & 93.91 & 94.23
 & 87.97 & 91.45 & 72.95 & 95.59 & 80.46 & 93.52 \\
 & \multirow{2}{*}{Wall} & Parallel
 & 95.51 & 95.95 & 93.24 & 91.11 & 91.06 & 91.06 & 93.27 & 92.71
 & 84.25 & 89.59 & 73.20 & 94.70 & 78.72 & 92.14 \\
 & & Vertical
 & 94.62 & 94.62 & 89.98 & 91.75 & 87.08 & 86.23 & 90.56 & 90.87
 & 76.29 & 90.29 & 72.54 & 80.57 & 74.41 & 85.43 \\
\midrule
\multirow{4}{*}{UR5}
 & \multirow{2}{*}{Table} & Parallel
 & 94.37 & 94.37 & 93.13 & 93.13 & 91.12 & 91.12 & 92.87 & 92.87
 & 83.85 & 89.23 & 72.55 & 93.40 & 78.20 & 91.31 \\
 & & Vertical
 & 95.97 & 95.97 & 94.01 & 93.87 & 91.92 & 91.92 & 93.97 & 93.92
 & 85.87 & 85.87 & 73.04 & 93.48 & 79.45 & 89.67 \\
 & \multirow{2}{*}{Wall} & Parallel
 & 95.66 & 95.66 & 92.38 & 91.83 & 91.45 & 91.45 & 93.16 & 92.98
 & 86.86 & 91.03 & 73.57 & 94.71 & 80.21 & 92.87 \\
 & & Vertical
 & 90.12 & 90.72 & 80.85 & 84.88 & 76.91 & 81.62 & 82.63 & 85.74
 & 80.24 & 85.16 & 68.95 & 92.57 & 74.59 & 88.86 \\
\midrule
\multicolumn{3}{@{}l}{\textbf{Average}}
 & \textbf{94.67} & \textbf{94.84}
 & \textbf{91.21} & \textbf{91.83}
 & \textbf{89.10} & \textbf{89.41}
 & \textbf{91.66} & \textbf{92.03}
 & \textbf{84.00} & \textbf{89.23}
 & \textbf{72.37} & \textbf{92.45}
 & \textbf{78.19} & \textbf{90.84} \\
\bottomrule
\end{tabular}%
}
\end{table*}

\begin{figure*}[t]
\centering
\includegraphics[width=\textwidth]{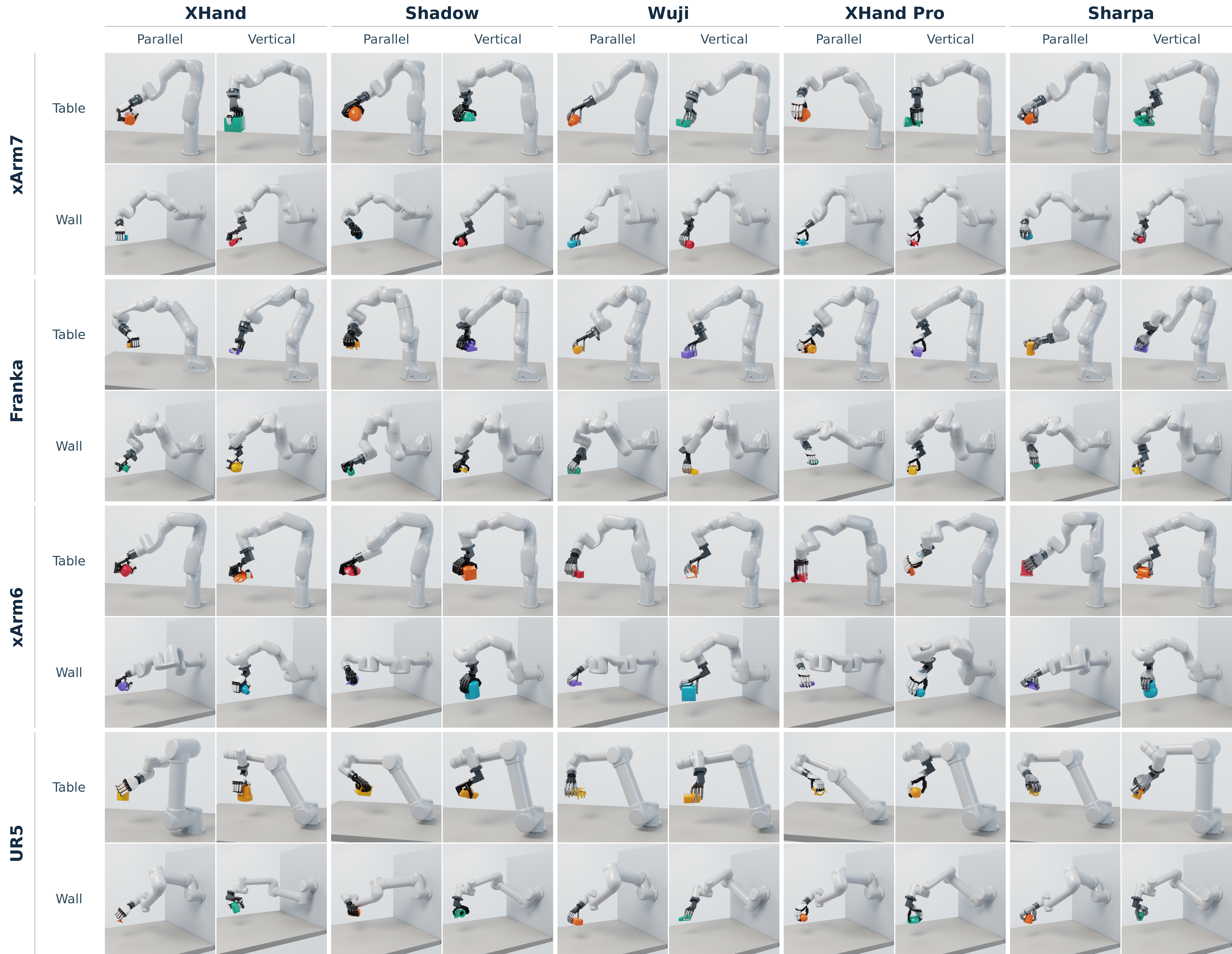}
\caption{\textbf{Tabletop general grasping visualization on all 80 embodiments.}}
\label{fig:cross_emb}
\end{figure*}

\subsection{Cross-Embodiment Transfer}
\label{sec:xemb_exp}

In this section, we examine whether a single grasping skill can be shared
across embodiments through two studies. The first focuses on general object
grasping, where a shared policy is tested on unseen hands and unseen arms,
both zero-shot and few-shot. The second extends this evaluation to a much
larger set of embodiments and to five harder grasping tasks, including
confined-space grasping.

\paragraph{General object grasping}
An embodiment here combines a hand, an arm, an arm mount on the table or on
the wall, and a parallel or vertical hand mount. A single shared code
policy is developed jointly on 24 training configurations: three hands
(XHand, Shadow Hand, and Wuji Hand), two arms (xArm7 and Franka), two arm
mounts, and two hand mounts. All configurations run the same code and
parameters; the policy adapts to each of them only through its URDF and
mounting transforms. We then test two unseen hands, XHand Pro and Sharpa,
and two unseen arms, xArm6 and UR5, under all four mount combinations, and
report zero-shot and few-shot results on each. This gives 80 embodiments in
total, all shown in Figure~\ref{fig:cross_emb}. All results on unseen
configurations use test objects, which are not seen during training.

Table~\ref{tab:xemb} reports the success rates. On the 24 training
configurations, the shared policy reaches 92.89\% on test objects against
93.01\% on training objects, so one program serves three hands and two arms
without overfitting to the objects. Transfer to unseen arms is nearly free:
with the seen hands, zero-shot success on xArm6 and UR5 is 91.66\%, only
1.2 points below the training arms, and few-shot tuning adds little. Unseen
hands are harder, with zero-shot success of 85.54\% for XHand Pro and
72.76\% for Sharpa on the training arms. Few-shot tuning closes this gap: XHand Pro and Sharpa rise to 90.58\% and
93.67\%, on par with the seen hands. Even when both the hand and the arm
are unseen, tuning lifts the average from 78.19\% to 90.84\%. Overall, a single code policy transfers to unseen arms and mounts at almost no cost, and matches seen-hand performance on unseen hands after at most 30
minutes of tuning.

\begin{table}[t]
\centering
\caption{\textbf{Cross-embodiment generalization at scale.}}
\label{tab:modular_scale}
\footnotesize
\setlength{\tabcolsep}{4pt}
\renewcommand{\arraystretch}{1.05}
\resizebox{\columnwidth}{!}{%
\begin{tabular}{@{}lccccc@{}}
\toprule
& & \multicolumn{4}{c@{}}{Unseen Components (Zero-Shot)} \\
\cmidrule(l){3-6}
Task & Seen & Connector & Hand & Arm & All Three \\
\midrule
\multicolumn{6}{@{}l}{\textit{Tabletop Grasping}} \\
Multi-object (2 objects)       & 75.95 & 73.60 & 79.20 & 73.09 & 36.55 \\
Dense clutter (9--15 objects)  & 84.75 & 85.59 & 73.33 & 76.86 & 48.76 \\
Dense clutter (16--25 objects) & 77.48 & 76.19 & 60.71 & 76.85 & 52.78 \\
Bimanual (with handles)        & 92.00 & 95.20 & 88.00 & 89.60 & 88.00 \\
Bimanual (without handles)     & 84.80 & 88.80 & 90.40 & 82.40 & 87.20 \\
\midrule
\multicolumn{6}{@{}l}{\textit{Confined-Space Grasping}} \\
In-cabinet (1 object)          & 88.00 & 93.60 & 73.60 & 88.00 & 85.60 \\
In-cabinet (4--5 objects)      & 84.00 & 89.60 & 79.20 & 83.20 & 84.00 \\
In-box (3--5 objects)          & 85.94 & 79.84 & 78.23 & 76.80 & 56.00 \\
In-box (5--7 objects)          & 79.03 & 73.98 & 74.40 & 65.55 & 61.79 \\
\midrule
\textbf{Average}               & \textbf{82.81} & \textbf{83.06} & \textbf{77.67} & \textbf{78.57} & \textbf{63.69} \\
\bottomrule
\end{tabular}%
}
\end{table}

\paragraph{Scaling to More Embodiments and Tasks.}
We further evaluate cross-embodiment generalization on five challenging grasping tasks using seven arms, six wrist connectors, and twelve dexterous hands, yielding 504 possible robot configurations. After filtering out infeasible configurations, we hold out one arm (xArm7), one hand (Allegro), and one connector ($45^\circ$ yaw) during policy development. For each task, we develop a single shared code policy and evaluate it on unseen objects across seen configurations and configurations with either one or all three components unseen, without additional tuning or code modifications.

As shown in Table~\ref{tab:modular_scale}, AgenDexGrasp achieves an average success rate of 82.81\% on seen configurations and comparable zero-shot performance of 83.06\%, 77.67\%, and 78.57\% on the unseen connector, hand, and arm, respectively. Even when all three components are simultaneously unseen, AgenDexGrasp maintains success rates of at least 84\% on both bimanual and in-cabinet grasping, demonstrating its ability to handle complex coordination and confined-space constraints across embodiments. These results highlight the generalizability of our shared code policies, demonstrating effective zero-shot cross-embodiment transfer beyond general object grasping to a broad range of challenging tasks and environments.

\begin{table*}[t]
\centering
\caption{\textbf{Experimental settings of learning-based baselines.}}
\label{tab:baseline_settings}
\footnotesize
\setlength{\tabcolsep}{6pt}
\renewcommand{\arraystretch}{1.2}
\resizebox{\textwidth}{!}{
\begin{tabular}{@{}lllll@{}}
\toprule
Task & Method & Embodiment & Test Objects and Trials & Evaluation Condition \\
\midrule
General objects
& $\mathcal{T(R,O)}$~Grasp~\citep{fei2025trograsp}
& Shadow, Allegro, Barrett
& 10 unseen objects, 3 × 100 grasps each
& Single object on the table \\
Tiny objects
& DemoGrasp~\citep{yuan2025demograsp}
& Franka FR3 + Inspire Hand
& 376 trials
& Downscaled objects with diameter $< 3.5$\,cm \\
Functional grasping
& CorDex~\citep{he2026cordex}
& Inspire Hand
& 9 categories, 3 objects each, 10 poses (270 trials)
& Six-direction stability only (no public region labels) \\
Multi-object grasping
& MoDex~\citep{xiong2026modex}
& Franka FR3 + Inspire Hand
& Two adjacent unseen objects (10,240 trials)
& Both objects grasped at once \\
Dense clutter
& AdaClearGrasp~\citep{chen2026adacleargrasp}
& xArm7 + XHand
& 70 trials with 6 obstacles
& Target grasped; clearing obstacles is allowed \\
Bimanual grasping
& DexMimicGen~\citep{jiang2025dexmimicgen}
& Two Franka Panda + two Inspire Hands
& 100 trials
& Load two objects onto tray and lift with both hands \\
In-cabinet grasping
& GR00T-N1.7 on BiDex-100~\citep{wang2026bidex}
& Two Franka FR3 + two Sharpa Hands
& 50 ID and 50 OOD trials
& Lower-shelf object retrieval and return \\
In-box grasping
& $\pi_{0.5}$ on BiDex-100~\citep{wang2026bidex}
& Two Franka FR3 + two Sharpa Hands
& 50 ID and 50 OOD trials
& Multi-object basket loading and ordered extraction \\
\bottomrule
\end{tabular}
}
\end{table*}

\begin{table}[t]
\centering
\caption{\textbf{Performance comparison with learning-based methods.}}
\label{tab:fair}
\footnotesize
\setlength{\tabcolsep}{3pt}
\renewcommand{\arraystretch}{1.0}
\resizebox{\columnwidth}{!}{
\begin{tabular}{@{}llcc@{}}
\toprule
Task & Baseline & Baseline SR & AgenDexGrasp SR \\
\midrule
General objects       & $\mathcal{T(R,O)}$~Grasp~\citep{fei2025trograsp}      & 94.6 & 98.1 \\
Tiny objects          & DemoGrasp~\citep{yuan2025demograsp}                   & 39.4 & 68.6 \\
Functional grasping   & CorDex~\citep{he2026cordex}                           & 60.0 & 82.2 \\
Multi-object grasping & MoDex~\citep{xiong2026modex}                          & 59.2 & 67.6 \\
Dense clutter         & AdaClearGrasp~\citep{chen2026adacleargrasp}           & 76.0 & 97.1 \\
Bimanual grasping     & DexMimicGen~\citep{jiang2025dexmimicgen}              & 88.7 & 100.0 \\
In-cabinet grasping (ID)  & GR00T-N1.7~\citep{wang2026bidex}                  & 70.0 & 96.0 \\
In-cabinet grasping (OOD) & GR00T-N1.7~\citep{wang2026bidex}                  & 0.0  & 98.0 \\
In-box grasping (ID)      & $\pi_{0.5}$~\citep{wang2026bidex}                 & 48.0 & 90.0 \\
In-box grasping (OOD)     & $\pi_{0.5}$~\citep{wang2026bidex}                 & 20.0 & 90.0 \\
\bottomrule
\end{tabular}
}
\end{table}

\begin{figure*}[t]
\centering
\includegraphics[width=\textwidth]{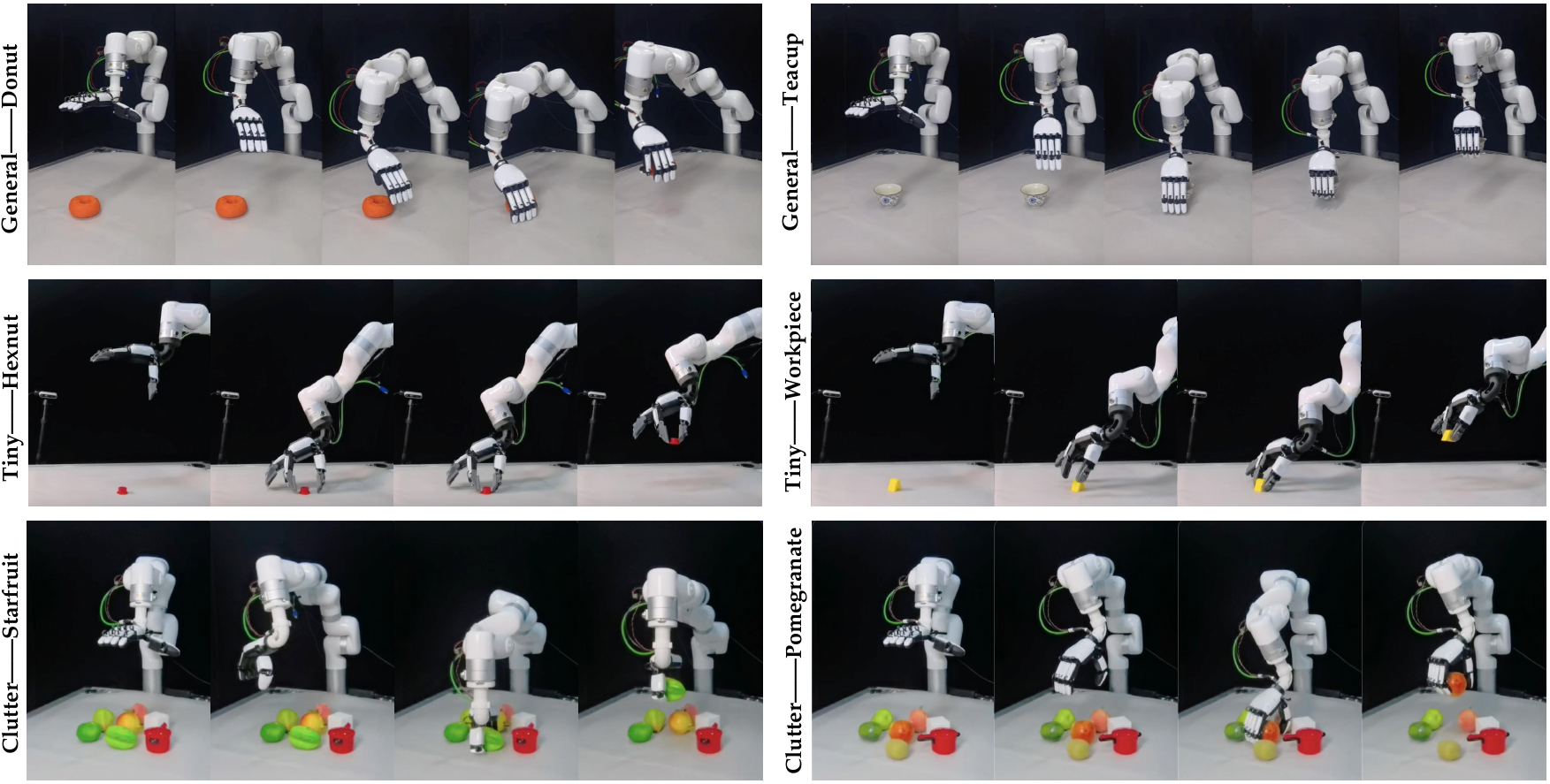}
\vspace{-20pt}
\caption{\textbf{Visualization of real-world dexterous grasping execution.}}
\label{fig:realworld}
\end{figure*}

\subsection{Comparison with Learning-Based Methods}
\label{sec:comparison}

\paragraph{Experimental settings}
We compare AgenDexGrasp with state-of-the-art learning-based methods, each
in its own simulator and with its own embodiment, objects, and success
criterion, as listed in Table~\ref{tab:baseline_settings}. Baselines with
released checkpoints are run head-to-head against our frozen code policy on
paired initial states. For the others, we follow the official protocol in
the same simulator and compare with the best reported success rate. Three
settings differ from the original protocols. DemoGrasp releases no
small-object split, so we construct one by downscaling unseen test objects;
our skill is developed on downscaled training objects, while DemoGrasp uses
its released general policy. CorDex releases its stability validator but
not its functional-region annotations, so we compare grasp stability only.
On BiDex-100~\citep{wang2026bidex}, the leaderboard policies are given RGB
image observations, whereas our code policy gets point clouds.

\paragraph{Results}
Table~\ref{tab:fair} shows that AgenDexGrasp outperforms the baselines on all eight tasks, with an average improvement of 20.5 percentage points on the in-domain splits. The advantage is particularly pronounced under distribution shift. On the two out-of-distribution splits of BiDex-100, AgenDexGrasp maintains its in-domain performance, whereas the average success rate of the VLA baselines drops from 59.0\% to 10.0\%. These results suggest that geometry-based code policies are more robust to distribution shifts than their learning-based counterparts. Beyond performance, each skill is represented as a readable program, allowing its behavior to be inspected and failures to be traced to specific rules. This explicit representation further enables targeted policy refinement without retraining.

\subsection{Real-World Experiments}
\label{sec:real}

We evaluate AgenDexGrasp in real world for general object grasping, tiny object grasping, and grasping in dense clutter. We use two Intel RealSense D435 cameras to capture RGB-D observations from complementary viewpoints. Given a manually specified bounding box in the initial frame, SAM2~\cite{ravi2024sam2} tracks and segments the target object throughout execution. We reconstruct the target object point cloud at each timestep by fusing the segmented depth observations from both cameras.

For general and tiny object grasping, we construct the environment point cloud by sampling points from the tabletop plane. For dense-clutter grasping, we additionally incorporate non-target points above the tabletop captured by both cameras to represent surrounding obstacles. For each task, we adopt the same success criterion as in simulation to ensure consistent evaluation across simulated and real-world settings. More videos and results are available on our website.
\section{Conclusion}
\label{sec:conclusion}

We presented AgenDexGrasp, a unified framework in which a coding agent
autonomously develops a library of closed-loop code policies for
general-purpose dexterous grasping. With the same agent and infrastructure,
the library covers ten grasping tasks on open tabletops and in confined
spaces, reaching an average success rate of 87.1\% in simulation and
outperforming specialized learning-based methods
under their own evaluation protocols. By replacing robot-specific constants
with rules written on geometric quantities computed from the URDF, a single
code policy is shared across hands, arms, and mounts: it transfers
zero-shot to unseen embodiments and matches seen-hand performance after at
most 30 minutes of few-shot tuning. These results suggest that executable,
inspectable programs developed by a coding agent are a practical
alternative to task-specific learned policies for dexterous grasping.

\bibliographystyle{plainnat}
\bibliography{references}

\end{document}